# Question-Bottleneck Scoring:

## Decomposing Expert Judgment into Questions for Decision Models

Jason Fan   Ayan Bandyopadhyay   Toby Oyetoke

Finic Technologies, Inc., San Francisco, CA

**ABSTRACT**

Experts often predict an outcome from a record by judging whether its details make sense together, such as whether a name, email address and postal address plausibly belong to one person. Such judgments are hard to encode as features for a conventional model. We describe Question-Bottleneck Scoring (QBS), which decomposes expert judgment into plain-language yes/no questions. A decision model, a language model that returns probabilities for a fixed set of answers instead of text, answers each question, and a logistic regression fitted on labeled records weights the log-odds of the answers.

We evaluate QBS on two tasks at one publicly listed financial services company. The first covers new accounts that were held on suspicion of fraud and then released; we predict which ones the company later labeled bad. We selected six questions on about 2,000 accounts and fitted a score that also uses the rule that flagged the account. On about 16,000 held-out accounts, AUC was 0.797 for QBS, 0.814 for the company's production gradient-boosted decision trees (GBDT, 300+ features) and 0.819 for the two combined. Below the GBDT's review threshold, QBS had higher AUC (0.689 vs 0.647; difference 95% CI 0.025 to 0.059). In a separate cross-fitted analysis of about 1,000 reviewer-approved accounts below the threshold, the half QBS ranked safest had an 18.6% bad-account rate, against 40.3% for the other half.

The second task is predicting, from first-week activity, which eventual regular users become power users. Mean cross-validated AUC was 0.796 for QBS, 0.790 for a GBDT trained on the same records and 0.805 for their combination. Both evaluations are retrospective. On both tasks the combined model had the highest AUC, which suggests that answers to plain-language questions can complement engineered features.

## 1 Introduction

Many predictions rest on expert judgment about a record. A fraud analyst looks at a new account and judges whether the person behind it is real; a clinician reads a patient's notes and judges the risk of readmission. Part of what they use is easy to express as a number or a category. The rest is a reading of what the record means: whether the details fit together, whether something is out of place, what a pattern of behavior says about intent. A person can assess these signals at a glance, but they are hard to encode.

When labeled history is available, such predictions are often made by gradient-boosted decision trees (GBDTs) over engineered features, a strong approach for tabular data [1]. GBDTs are very good at signals that can be expressed as a column of numbers or categories, and weaker at the judgments above. In practice, cases the model cannot resolve often go to a person.

Language models can make many of these judgments directly. Decision models are language models built for this use: given a question with a fixed set of answers, they return a probability for each answer instead of generating text [2]. One could simply ask a decision model the final question, such as “is this account fraudulent?” That leaves two problems. The answer is hard to audit, because it does not show which judgments it rests on. It is also not fitted to the outcome of interest, which may depend on the population and on how the outcome is defined.

QBS splits the work instead. An expert rarely decides in a single step; they ask a series of smaller questions. A fraud analyst might ask: Does the email fit the name? Is the address written the way people there write addresses? Does the profile hang together as one person? QBS asks a decision model questions of this kind, takes the probability of “yes” for each, and lets a logistic regression learn how much each answer should count. The questions form a bottleneck: the score sees each record mainly through a set of answers that a person can read and check.

Nothing in the method is specific to one domain. It needs records that can be written as text, labeled outcomes, and questions a knowledgeable person would ask. We test it on two different prediction tasks, both with data from one financial services company: which accounts released after a fraud hold turned out bad (Sections 4–5), and which regular users became power users (Section 6). Whether it works as well in other fields remains to be tested.

**Terminology.** “Expert judgment” means the kind of assessment a trained reviewer makes when reading a record. QBS breaks this kind of judgment into questions, but it is fitted to outcomes, not to experts’ verdicts. “QBS” refers to the full score described here. “The decision model” is the model that answers the questions. “GBDT” refers to models trained with gradient-boosted decision trees.

**Contributions.**

- **A method.** QBS decomposes a judgment into yes/no questions, uses the log-odds of a decision model’s probability of yes as features in a logistic regression, and chooses the questions from a candidate pool using labeled records. A reference implementation is public.
- **A comparison with a production model, and an analysis of reviewer-approved accounts.** On onboarding fraud, we compare QBS with a mature production GBDT on about 16,000 held-out accounts, and separately analyze about 1,000 accounts that reviewers approved, using cross-fitted scores. QBS had higher AUC than the GBDT below the GBDT’s review threshold and lower AUC above it; combined, the two had the highest AUC overall (Sections 5.1–5.2). Among reviewer-approved accounts, QBS’s ranking separated a low-risk half from a high-risk half (Section 5.3).
- **A second task.** With new questions and the same method, QBS predicted which regular users would become power users about as well as a GBDT trained on the same records, and the combination did better (Section 6).

## 2 Related work

**Concept bottlenecks.** QBS is related to concept bottleneck models [3], which predict the outcome only through a small set of human-meaningful intermediate concepts. QBS takes its name from them: plain-language questions form the bottleneck. Language models have been used to propose and score such concepts for text classification [4].

**Answers as features.** Several methods use a language model’s answers as features for a simple model. CHiLL trains a linear classifier on answers to clinician-written questions about clinical notes (either the yes/no answer or the probability of “yes”), matching hand-built features on tasks such as 30-day readmission [5], and later work combines evidence extracted from health records with interpretable models to flag risk of missed diagnoses [6]. QA-Emb builds interpretable text embeddings in which each feature is the answer to a yes/no question, and trains them by selecting questions; its main application is predicting brain responses to language [7]. Rule Forest is the closest in application: a language model writes yes/no questions, and the strongest are combined in an equal-weight scorecard to predict which startup founders succeed and which microloans fail to attract funding [8]. Equal and learned weights performed about the same there, and the scorecard's advantage appeared largest when positive cases were rarest. QBS instead fits a weight for each question on the log-odds of the answers. In our first task, outcomes are not rare: about a third of the accounts below the review threshold turned out bad.

**Probabilities from language models.** Language models can give well-calibrated probabilities for true/false questions when asked in the right format [9]. Decision models return a probability for each answer directly. On tabular data they performed as well as general-purpose language models at lower cost, though every model tested was sensitive to how the table was organized [2]. In another study they were the best of the models tested without task-specific training, while trees trained on each dataset did better on most datasets [10]. QBS uses the decision model differently: it answers intermediate questions, and a small model fitted on labeled outcomes makes the prediction.

The components of QBS are therefore not new, and its scoring step is close to CHiLL's probability variant. The main contribution is the evaluation. On onboarding fraud we compare QBS with a mature production GBDT and examine outcomes within accounts the company's reviewers approved; on power users we compare it with a GBDT trained on the same records.

## 3 Method

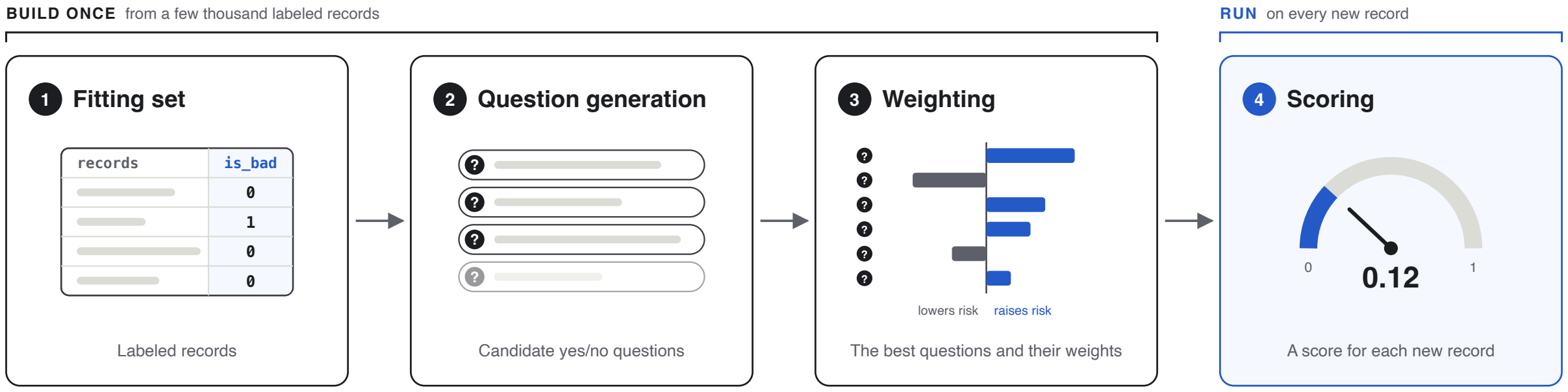

**Figure 1.** The four steps of QBS. The first three build the score once, from a few thousand labeled records; the fourth runs on every new record.

A reference implementation of all four steps is available at github.com/finic-ai/question-bottleneck-scoring under the MIT license. It works with any model that returns a probability for each question. We describe each step using the first task, onboarding fraud, as the example; the second task (Section 6) follows the same steps with different questions.

***Fitting set*** QBS starts from labeled records in the same format the decision model will receive at scoring time. For onboarding fraud we prepared about 2,000. Each record held one account's data as it stood at the moment of the decision: sign-up details, identity and contact checks, device and network data, logins and links to other accounts. Each also had an `is_bad` label: true if the account turned out bad, false if it turned out good.

***Question generation*** The candidate questions break the overall judgment into parts that can each be answered from the record. For onboarding fraud we wrote 88, drawing on our own experience and on candidates proposed by an AI coding assistant (Claude Code). They ranged from narrow checks (“Does the phone number’s country code match the account’s residence country?”) to holistic judgments (“Would a careful person looking at the email, phone and address believe they belong to one real individual?”).

***Weighting***

- The decision model answered every candidate question for every record, returning the probability that the answer is yes. It answered all of a record’s questions in a single call and never saw the `is_bad` label.
- The probabilities were converted to log-odds and standardized, and an L2-regularized logistic regression was fitted on them with `is_bad` as the label. Each set of questions was judged by its AUC under 5-fold cross-validation.
- Forward selection found the combination of questions that best predicted outcomes: starting with none, we added whichever question raised the cross-validated AUC most, and stopped when the gain leveled off.
- Six of the 88 questions were selected (listed in Section 5.5). The final regression used their six answers plus one categorical input, the in-house rule that had flagged the account. It was fitted on all fitting-set records and then frozen.

***Scoring*** To score a new record, we sent it to the decision model with the six questions. The frozen regression combined the six answers’ log-odds with the rule that flagged the account into a score. Every model comparison in Sections 5.1 and 5.2 comes from scoring the other 16,000 accounts this way.

Question selection is optional. It narrows the candidates to a small set that is cheaper to answer at scoring time. In our data, a regression on all 88 candidate questions reached about the same cross-validated AUC as the six selected ones, at roughly 15 times the number of questions per record.

# 4 Evaluation setup: onboarding fraud

## 4.1 Data

The data come from a leading publicly listed financial services company. The evaluation covers about 18,000 accounts that the company’s controls held at sign-up on suspicion of fraudulent or unauthorized account creation, and later released. Each account carries the company’s own outcome label, set within about 90 days:

- **Good:** a legitimate customer.
- **Bad:** attempted fraud or money laundering, or was otherwise blocked for abuse or illegal activity.

We reconstructed each account’s records to approximate the information available at the review decision, shortly after the account was created. The production GBDT scored accounts at sign-up, slightly earlier (Section 8.2). Labels were assigned by the company within about 90 days, partly from later account restrictions.

To protect the company’s confidentiality, account counts are rounded, the production score is reported as percentiles of its own distribution rather than on its native scale, and the company’s internal activity thresholds are described rather than quoted. Model performance figures are reported as measured.

## 4.2 Baselines

- **The production GBDT:** the company’s in-house onboarding model, using over 300 features and trained on the company’s historical outcome labels.
- **Human reviewers:** the company’s analysts, who spent an average of 7 minutes per account review.

## 4.3 Protocol

- **Fitting:** the questions and weights were fitted on the roughly 2,000 human-reviewed accounts and frozen.
- **Held-out test:** all model comparisons are on the other 16,000 accounts, which QBS never saw.
- **Human comparison:** on the reviewed accounts themselves, each account was scored by a model fitted without it (5-fold cross-fitting, grouped by customer).
- **Uncertainty:** confidence intervals come from a 2,000-sample paired bootstrap.

## 4.4 Metrics

- **AUC** is the probability that a randomly chosen bad account is scored as riskier than a randomly chosen good one; 0.5 is chance and 1 is perfect.
- **Discrimination above chance** is AUC minus 0.5. We report relative gains on this quantity, because a gain from 0.55 to 0.60 matters more than the raw difference suggests.
- **Average precision** summarizes how well a score finds bad accounts at every cut-off; an unranked list scores the base rate of bad accounts.

We report results in the below-threshold segment, accounts whose GBDT score fell below the company’s review threshold, because that is where the company sends accounts to people. We also break results down by the GBDT’s score, to show where each approach is strong, and report the full population.

# 5 Results: onboarding fraud

## 5.1 Where each approach is strong

Splitting the held-out accounts by the GBDT’s own score shows a clear division of labor (Figure 2). The company’s review threshold falls at the 43rd percentile of the production score; below it, accounts go to human review. There the GBDT ranks accounts only modestly better than chance, and QBS is well ahead: AUC 0.673 vs 0.595 in the lowest 28% of scores, and 0.653 vs 0.546 from the 28th to the 43rd percentile, where outcomes are closest to a coin flip (50% bad). In the top 57%, the GBDT is ahead (0.734 vs 0.709). Below the review threshold QBS had higher AUC than the GBDT; above it, the GBDT did.

Taken as a whole, the segment below the threshold holds about 7,000 held-out accounts (35.7% bad). There, QBS had higher AUC than the GBDT, and the combination higher still; QBS alone had the highest average precision (Table 1).

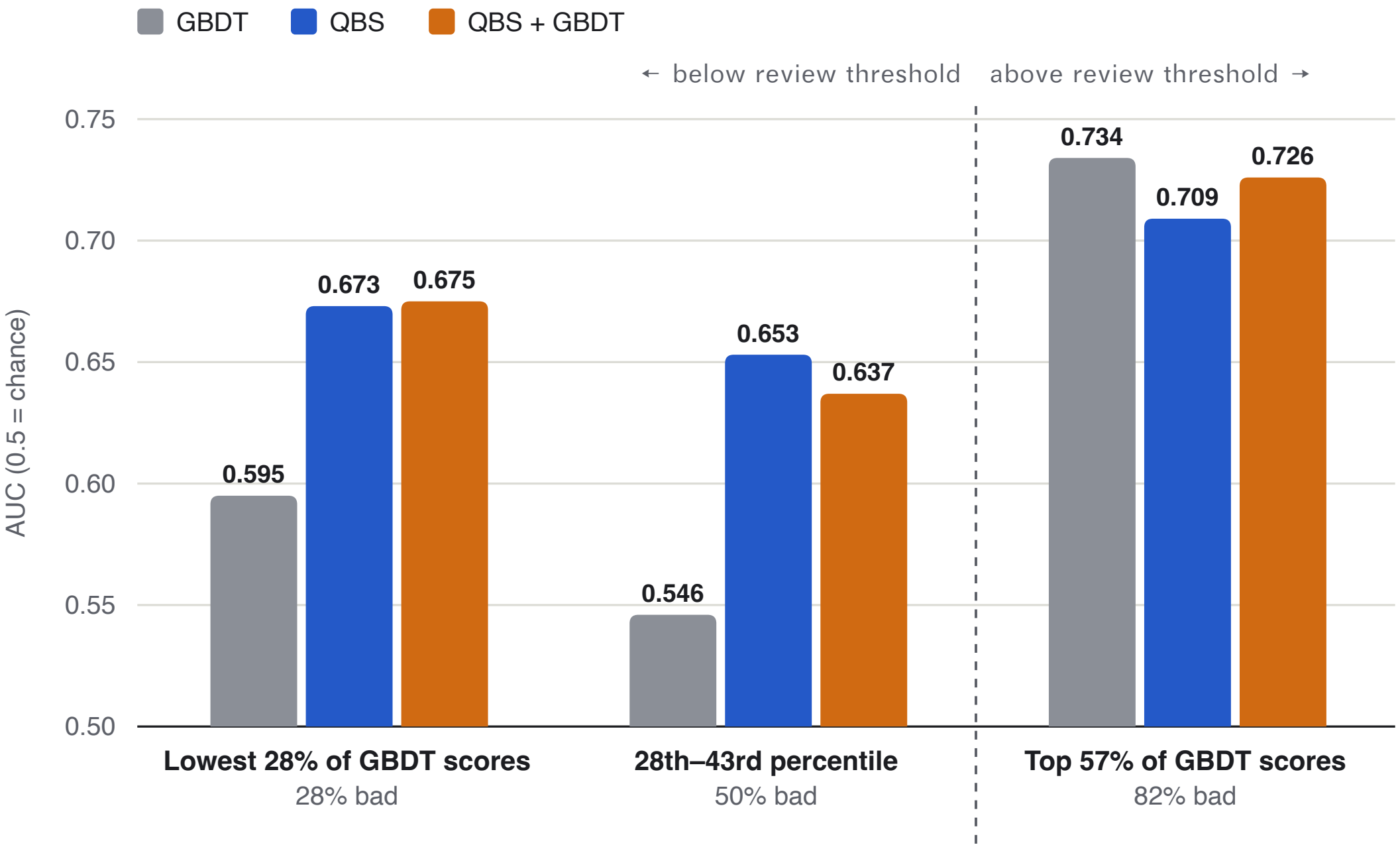

**Figure 2.** How well each score separates good from bad accounts, by GBDT score band (held-out, $n \approx 16,000$). Bands are percentiles of the production score. AUC within each band; 0.5 is chance. 95% bootstrap intervals for QBS minus GBDT: +0.055 to +0.103 in the lowest 28%, +0.074 to +0.137 from the 28th to the 43rd percentile, and −0.040 to −0.011 in the top 57%. Within a narrow band every score’s AUC is lower than across all accounts, the GBDT’s most (see Section 8.2).

**Table 1.** Discrimination below the review threshold. Relative to chance, QBS raises the GBDT’s discrimination by 29% (0.189 vs 0.147 above 0.5), and QBS + GBDT by 35%. Average precision for finding bad accounts rises 18%.

| Held-out, below threshold ($n \approx 7,000$) | AUC | Δ AUC vs GBDT (95% CI) | Average precision (bad) |
| --- | ---: | ---: | ---: |
| Production GBDT (300+ features) | 0.647 | – | 0.483 |
| QBS (6 questions + flagging rule) | **0.689** | +0.042 (+0.025 to +0.059) | **0.571** |
| QBS + GBDT score | **0.699** | +0.052 (+0.041 to +0.064) | 0.565 |

Operationally, what matters is how clean the approved accounts are. Figure 3 shows the bad-account rate if the company approved its safest accounts automatically. The combined score had the lowest rate at 10%, 25% and 50% approval, and QBS alone at 75% and 90%. At 10% approval, the GBDT alone (17.6%) was slightly better than QBS alone (18.1%).

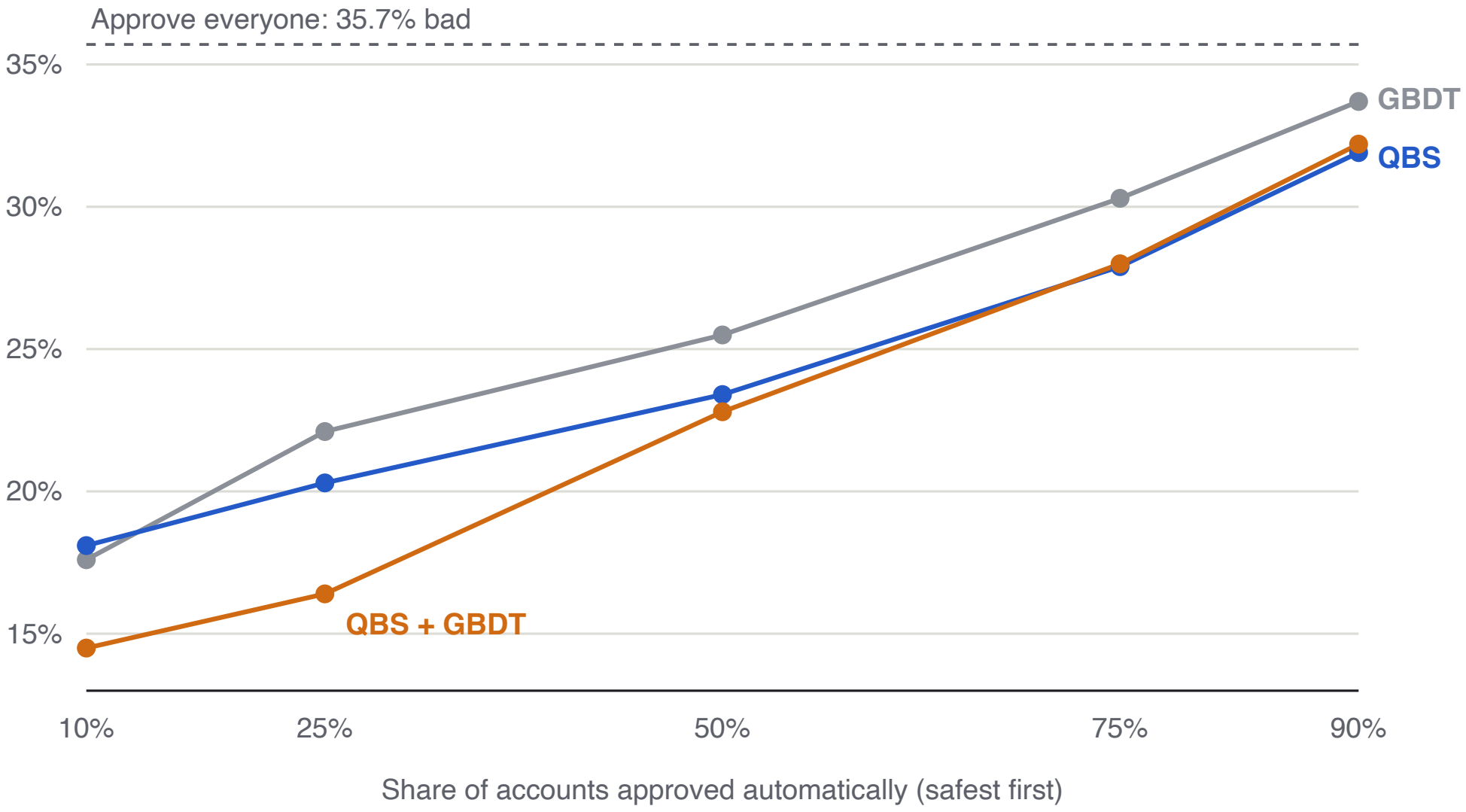

| Approved automatically | GBDT | QBS | QBS + GBDT |
| --- | ---: | ---: | ---: |
| Safest 10% | 17.6% | 18.1% | **14.5%** |
| Safest 25% | 22.1% | 20.3% | **16.4%** |
| Safest 50% | 25.5% | 23.4% | **22.8%** |
| Safest 75% | 30.3% | **27.9%** | 28.0% |
| Safest 90% | 33.7% | **31.9%** | 32.2% |

**Figure 3.** Bad-account rate among auto-approved accounts, below the review threshold (held-out, $n \approx 7,000$). At 90% approved, QBS lets in about 110 fewer bad accounts than the GBDT (95% CI 80 to 142 fewer).

The two scores are complementary. The GBDT is competitive at the very top of the ranking, and it was trained on the same kind of label used for this evaluation. Adding QBS to it gives the cleanest approvals at low and middle approval rates.

## 5.2 The full population

Across all 16,000 held-out accounts, including those the GBDT already scores as clearly risky, the GBDT alone has an AUC of 0.814 and QBS alone 0.797. The combination, which adds the GBDT score as one more input to QBS's logistic regression, reaches 0.819, above both: +0.005 over the GBDT (95% CI +0.001 to +0.010) and +0.022 over QBS (+0.018 to +0.025). Above the review threshold, the production model's 300+ features remain the strongest single signal. QBS's advantage is in the accounts below the review threshold, which is where review cost is spent.

## 5.3 Within reviewer-approved accounts

About 1,000 accounts below the threshold went to human review and were approved; 29.5% of them turned out bad. Each was scored by a model fitted without it (cross-fitting). QBS's ranking of these accounts finds bad accounts with an average precision of 0.52, against 0.30 for an unranked list. Splitting them at the median QBS score, the safer half went bad 18.6% of the time and the riskier half 40.3% (Table 2).

**Table 2.** Reviewer-approved accounts below the review threshold, split at the median cross-fitted QBS score. At a less strict cut-off, the safest 69% by QBS went bad 20.8% of the time.

| Reviewer-approved, below threshold ($n \approx 1,000$) | Safer half by QBS | Riskier half | All |
| --- | ---: | ---: | ---: |
| Accounts | 500 | 500 | 1,000 |
| Bad-account rate | **18.6%** | 40.3% | 29.5% |
| Analyst time at 7 min per account | ≈ 58 hours | ≈ 58 hours | ≈ 117 hours |

This points to a triage policy in which QBS approves its safest accounts and sends the rest to reviewers. For these accounts, approving the safer half automatically would have left outcomes unchanged and saved about half the review time. We could not test the policy on the full queue: the sample contains only accounts reviewers approved, so it does not show how QBS would treat accounts they rejected, or how many of those it would have approved.

## 5.4 Speed and cost

The decision model answered all questions for an account in a single call:

- **Latency:** 0.48 seconds median and 0.79 seconds at the 95th percentile, end to end over the model provider's API, against 7 minutes for a manual review.
- **Input size:** about 2,400 tokens per account.
- **Cost:** about $0.08 of model compute per 1,000 accounts at the provider's list price at the time of writing.

Fitting the score took about 2,000 labeled examples. Adding a signal means writing a new question, which in principle lets domain experts extend the score without building new feature pipelines; we did not evaluate this.

## 5.5 The six questions

Forward selection kept these six questions:

1. Would a careful person looking at the email, phone and address believe they belong to one real individual?
2. Is the address written the way people in that country normally write addresses?
3. Does the email address fit someone from the account's country (language, naming conventions, local providers)?
4. Does the account look set up to receive payments from scam victims?
5. Does the phone number's country code match the account's residence country?
6. Does the identity look synthetic: real-looking pieces (name, address, phone, email) that don't belong together?

Five of the six are judgments about whether the account's details fit together or fit local conventions; one is a narrow check on the phone country code. We did not measure each question's individual contribution.

# 6 A second task: predicting power users

To test QBS on a question that has nothing to do with fraud, we used a second dataset from the same company: 10,000 consumer accounts opened in June 2026, with every record of what they did in their first seven days. Each account was labeled from its activity over the following three months: whether it became a regular user, paying in most weeks, and whether it became a power user, clearing the company's own thresholds for annual transaction count and payment volume.

The method was the same. The decision model answered plain-language questions about each account's first-week records, and a logistic regression weighted the answers. Only the questions were new, written about how people used the account rather than about who they are. The strongest included:

- Is the user's activity growing over the week?
- Is the user exploring the service beyond what initially brought them there?
- Does the user live in a country where the service is popular?
- Does the account look opened for a single need, after which the user will forget about it? (A yes points away from becoming a regular.)

We compared QBS with a GBDT trained on the same records, using 293 features built from the same first week, on the same accounts and the same cross-validation folds. Neither saw the company's own model scores. As in Section 5, we also combined the two, here as a single GBDT given both the features and QBS's answers.

**Table 3.** Predicting from the first week (held-out accounts, AUC). Mean AUC over repeated 5-fold cross-validation (15 folds); 0.5 is chance. The questions were chosen on a separate 35% of accounts, and these results are on the other 65%. For regular users, accounts the company tagged as bad count as not becoming regulars. QBS here weights 63 questions.

| Question | Accounts | GBDT | QBS | QBS + GBDT |
| --- | ---: | ---: | ---: | ---: |
| Of users who later became regulars, who became a power user? | 3,000 | 0.790 | 0.796 | **0.805** |
| Users who made no payment in week 1: who became a regular? | 3,000 | 0.813 | 0.822 | **0.826** |
| Users who paid on just one day: who became a regular? | 1,000 | 0.665 | **0.707** | 0.688 |

On predicting power users among users who later became regulars, QBS and the GBDT were about even: QBS was ahead in 8 of 15 folds. The combination, a GBDT given both the features and QBS's answers, was ahead of the GBDT alone in all 15. The repeated folds overlap, so these counts are not independent. QBS also led on predicting which users would become regulars. Its lead was largest for users who paid on just one day (0.707 vs 0.665), the accounts with the least activity for a GBDT to count; there the combination fell between the two.

The pattern matches the onboarding results. The GBDT counts: how many payments, on how many days, in which country. QBS reads what the activity means: whether use is growing, whether the user is exploring, whether the account served a one-off need. The scores rank users well but are not accurate one account at a time, so they suit inexpensive actions, such as where to spend onboarding help, rather than costly ones.

This GBDT is not a production model. We trained it on the same few thousand accounts as QBS, which makes it a like-for-like comparison but a weaker baseline than a model trained on a company's full history.

## 7 Discussion: QBS and GBDTs

QBS and a GBDT are not alternatives of the same kind. A GBDT is a model; QBS is closer to a way of extracting features that carry semantic information a GBDT's inputs lack, followed by a simple model on top. QBS's answers or scores can also serve as features in a GBDT, and in our results the combinations did best overall (Sections 5.2 and 6).

### 7.1 Where QBS is strong

We expect QBS to be most useful for judgments where the signal lives in fields like names, local formats, free text and patterns of activity. Our experiments do not isolate these cases; the examples below illustrate the kind of question we have in mind:

- **Whether an email address looks real:** a plausible name-based handle at a common local provider, or a random string at a disposable domain.
- **Whether a merchant name looks legitimate:** a real business that sells what the account says it sells, or a shell name or an imitation of a known brand.
- **Whether the name, address and phone number belong to one person,** and whether the address is written the way people in that country write addresses.
- **Free text,** such as business descriptions, support messages or appeal statements, which carry intent and context that numbers miss.
- **What a pattern of activity says about a person:** whether use is growing over the week, whether the user is exploring beyond the one payment that brought them, or whether the account looks opened for a single, one-off need (Section 6).

### 7.2 Where QBS is weak

We expect QBS to be weaker than statistical methods at numeric values and categorical fields (fields that take one of a fixed set of values, such as a country, an account type or the result of a document check). For example:

- **Amounts, counts and rates:** transaction sizes, the number of accounts sharing a device, logins in the past hour.
- **Codes and categories:** country, device type, verification result, the rule that flagged an account.

### 7.3 Tradeoffs

Table 4 summarizes how we expect the two approaches to differ in practice.

## 8 Limitations

### 8.1 What may understate QBS

- **QBS saw much less data.** QBS's records held far fewer fields than the GBDT's 300+ features, and its six weights were fitted on about 2,000 labeled accounts rather than the company's full labeled history. Richer records may improve it; we have not tested this.
- **The GBDT was trained on this kind of label.** Both methods are scored against the outcome label the GBDT was built to predict. QBS's questions describe the account in general terms; only the choice of six and their weights were fitted to the label. Part of the label comes from the company's later restrictions, which may themselves use the GBDT score.

**Table 4.** GBDT and QBS compared, as we expect them to differ in practice. Only the QBS cost was measured (Section 5.4); the other rows describe the design and were not tested.

| | GBDT | QBS |
|---|---|---|
| **Best at** | Numeric and categorical data; fine-grained statistical patterns across many fields | Judgments about what the data means: names, emails, addresses, free text, patterns of activity |
| **Weaker at** | Meaning that is hard to turn into numeric features | Precise numeric analysis: amounts, counts, rates and exact thresholds |
| **Labeled data needed** | A large labeled history, which must keep growing to retrain the model | Enough labels to choose questions and fit a handful of weights (about 2,000 here) |
| **Who extends it** | Data scientists and ML engineers, who design features and maintain the pipelines that compute them | Domain experts and analysts, who write new questions in plain language (not evaluated here) |
| **Changing conditions (drift)** | Needs retraining as customer behavior, fraud tactics and upstream data change | Untested. Questions describe meaning rather than patterns in past data, which may make them more stable; the weights still need refitting |
| **Explainability** | Attributions over hundreds of engineered features | Each score decomposes into a few answers that can be checked against the record |
| **Cost** | Feature pipelines and model training; low per decision | A logistic regression fitted on about 2,000 accounts; about $0.08 per 1,000 accounts in model compute at list price |

## 8.2 What may overstate QBS

- **The below-threshold segment is defined by the GBDT's own score.** Keeping only accounts below its threshold narrows the spread of GBDT scores, which by itself lowers the GBDT's AUC inside the segment. QBS's scores are not narrowed the same way, and the effect is stronger within the narrower bands of Figure 2. Yet in the top band, which is restricted in the same way, the GBDT stays ahead, so the restriction alone does not explain QBS's lead below the threshold. The full-population comparison in Section 5.2 has no such restriction.
- **QBS may have seen slightly later information.** The GBDT scores an account at sign-up. QBS read the records as of the decision, shortly afterwards, so it may have seen early activity the GBDT did not. The records were also reconstructed after the fact, so some later information may have slipped past the cut-off.

## 8.3 Scope

- **One answering model.** All answers came from a single proprietary decision model. We did not test whether general-purpose LLMs, or yes-token probabilities from open-weight models, would do as well; the reference implementation supports swapping in any model that returns probabilities.
- **One company.** The method is general in form, but both tasks use data from one financial services company, and both predict outcomes for its accounts. We have not tested it in other fields.
- **One period and population per task.** The fraud evaluation covers accounts held at sign-up over four months and later released, not all sign-ups, and the power-user evaluation covers one month of new accounts.

- **Reviewer comparison.** The triage analysis uses only accounts reviewers approved, so it does not measure agreement with reviewers’ rejections.
- **Source of the questions.** We wrote the questions ourselves with help from an AI assistant. We did not elicit them from the company’s reviewers, or measure how closely they match the questions reviewers ask.
- **No ablations.** We did not compare the six answers without the flagging rule, the rule alone, or a single end-to-end question to the same model. Part of QBS’s performance may come from the rule input.

## 9 Conclusion

QBS decomposes expert judgment into plain-language questions, has a decision model answer them with probabilities, and weights the answers with a logistic regression fitted on labeled outcomes. On real onboarding decisions, QBS fitted on about 2,000 labeled accounts came within 0.02 AUC of a mature production GBDT overall, had higher AUC than it below its review threshold, and slightly improved on it when the two were combined. Among accounts reviewers approved, its ranking separated a half that went bad 18.6% of the time from a half that went bad 40.3% of the time. With different questions, it was on par with a GBDT at predicting which regular users would become power users. In this evidence, QBS is most useful alongside an existing model, as a source of features that model lacks. The method could be applied wherever an expert’s reading of a record carries information that engineered features miss, but tests in other fields, at other institutions and with other answering models are needed to establish how far these results generalize.

## Code and data availability

The reference implementation is at github.com/finic-ai/question-bottleneck-scoring (MIT license). The account data belong to the partner company and cannot be shared.

## Use of AI tools

An AI coding assistant (Claude Code) proposed some of the 88 candidate questions, and AI tools were used to help edit the text. The authors reviewed all content and take full responsibility for it.

## Competing interests

The authors are affiliated with Finic Technologies, Inc., which develops the decision model used in this paper.